\pdfoutput=1
\documentclass{article}

\usepackage{microtype}
\usepackage{graphicx}
\usepackage{subcaption}
\usepackage{booktabs}
\usepackage{multirow}
\usepackage{tabularx}
\usepackage[table]{xcolor}
\usepackage{xurl}
\usepackage{placeins}
\usepackage[hyperfootnotes=false]{hyperref}

\usepackage[preprint]{icml2027}

\usepackage{amsmath}
\usepackage{amssymb}
\usepackage{mathtools}
\usepackage{amsthm}
\usepackage[capitalize,noabbrev]{cleveref}

\theoremstyle{plain}
\newtheorem{proposition}{Proposition}

\theoremstyle{definition}

\theoremstyle{remark}

\newcommand{\Method}{Midrank}
\definecolor{avgcol}{HTML}{F4F6F8}
\newcommand{\submidrule}{\arrayrulecolor{gray!40}\specialrule{0.3pt}{2pt}{2pt}\arrayrulecolor{black}}
\newcommand{\subcmidrule}[1]{\arrayrulecolor{gray!40}\cmidrule[0.3pt](l){#1}\arrayrulecolor{black}}

\icmltitlerunning{Beyond Ranking: How Score Spacing Shapes Visual Token Pruning}

\begin{document}

\twocolumn[
  \icmltitle{Beyond Ranking: How Score Spacing Shapes Visual Token Pruning}

  \begin{icmlauthorlist}
    \icmlauthor{Wujie Sun}{zju}
    \icmlauthor{Can Wang}{zju}
    \icmlauthor{Defang Chen}{ucb}
  \end{icmlauthorlist}

  \icmlaffiliation{zju}{Zhejiang University}
  \icmlaffiliation{ucb}{University of California, Berkeley}
  \icmlcorrespondingauthor{Defang Chen}{defchern@berkeley.edu}

  \icmlkeywords{Multimodal Large Language Models, Visual Token Pruning, Determinantal Point Processes, Maximal Marginal Relevance, Score Spacing}

  \bigskip
]

\printAffiliationsAndNotice{}

\begin{abstract}
Visual token pruning increasingly relies on selection rules that balance token importance scores against visual diversity. We show that changing only the spacing between these scores, while preserving their ranking, can alter which tokens are retained and even reverse which rule performs better. We analyze two representative selection rules, determinantal point processes (DPP) and maximal marginal relevance (MMR). Because DPP relies on score ratios while MMR relies on differences, the same spacing change can shift them in opposite directions. Across five models, three benchmarks, and two pruning budgets, switching from standard Min--Max to rank-based spacing replaces an average of 15--29\% of DPP's retained tokens and 50--54\% of MMR's. The performance gap between DPP and MMR changes significantly in seven of ten model--budget settings, with reversals observed in both directions. At both budgets, changing score spacing produces a larger mean absolute change in downstream performance than switching between the two rules. Score spacing is therefore not an incidental default and should be treated explicitly alongside the selection rule when designing or evaluating diversity-aware pruning methods.
\ificmlshowauthors
  Code is available at \href{https://github.com/zju-SWJ/ScoreSpacing}{\mbox{https://github.com/zju-SWJ/ScoreSpacing}}.
\else
  Code is available in the supplementary material.
\fi
\end{abstract}

\section{Introduction}
\label{sec:intro}

Multimodal large language models encode images as hundreds or thousands of visual tokens \citep{bai2025qwen2, bai2025qwen3, wang2025internvl3, li2024llava, qwen4-35ba3b}, raising inference cost and memory use. Visual token pruning lowers this overhead by keeping a subset of tokens, with practical gains depending on where to prune, how to score tokens, and how to handle discarded ones \citep{yuan2026reducing}.

When pruning relies on a single criterion, score values play a limited role: top-$k$ selection \citep{chen2024image} depends only on token rankings, while pure-diversity selection \citep{alvar2025divprune} ignores importance scores altogether. To capture both signals, recent methods balance token importance against visual diversity via subset-selection rules, notably determinantal point processes (DPP) \citep{zhang2025beyond,zhu2026robustpruner}, maximal marginal relevance (MMR) \citep{wang2026posprune,lee2026iwp,li2026echoprune,tan2026idpruner}, and visual coverage \citep{deng2025scope,dong2026mmtok,zhu2026who}.

Once a rule combines importance with diversity, a token ranked lower in importance can win if its complementary visual content outweighs how far its score falls behind. Whether it wins therefore depends not only on token rankings, but on score spacing. Existing methods apply Min--Max scaling or design custom score mappings for a given rule \citep{zhang2025beyond,tan2026idpruner,deng2025scope,liu2026crisprune,zhu2026who,wang2026glance}. In this paper, we show that changing score spacing alone can substantially alter which tokens are retained and even reverse which selection rule performs better.

\begin{figure*}[t]
  \centering
  \includegraphics[width=\textwidth]{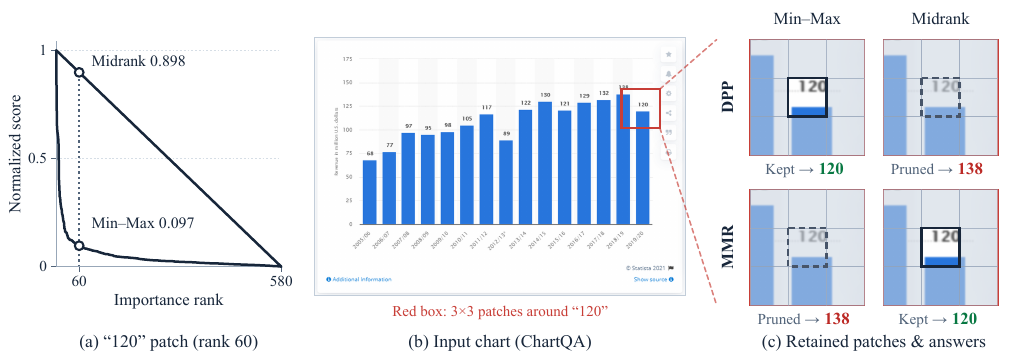}
  \caption{ChartQA example (``How much money did the Calgary Flames make in the 2019/20 season?'', answer: 120) on Qwen2.5-VL-7B keeping 72 of 580 visual tokens at layer 2. In (c), unshaded patches are kept and shaded patches are pruned.}
  \label{fig:teaser}
\end{figure*}

\Cref{fig:teaser} illustrates how DPP and MMR respond to the same change in score spacing. Min--Max scaling preserves the relative sizes of the original score gaps, while \Method{} assigns equally spaced scores in the absence of ties. Under Min--Max, DPP retains the ``120'' patch and the model correctly answers 120, while MMR discards it and answers 138. Under \Method{}, both the selection decisions and the answers are reversed.

DPP and MMR respond oppositely because they weigh a token's importance advantage differently: DPP relies on score ratios, whereas MMR relies on differences. Across our experiments, attention-based importance scores drop sharply near the top of the ranking and cluster near zero farther down, as in \cref{fig:teaser}(a). In the compressed tail, two scores can differ by a large ratio yet a tiny gap. Spreading them evenly with \Method{} lifts the clustered values, shrinking their ratios while widening their gaps. As a result, the more important token's advantage weakens under DPP but strengthens under MMR. Overall, switching to \Method{} shifts DPP toward diversity and MMR toward importance.

These selection shifts directly alter downstream performance. Across five models, three benchmarks, and two pruning budgets, switching both rules from Min--Max to \Method{} changes their performance gap and reverses which rule leads in both directions. The same sensitivity to score spacing extends to coverage-based selection, rank-only power mappings, additional benchmarks, and other pruning layers.

More importantly, score spacing can outweigh the choice of selection rule itself. At both budgets, switching between Min--Max and \Method{} produces a larger mean absolute change in downstream performance than switching between DPP and MMR, and no single mapping is best across all rules and models. Score spacing therefore belongs alongside token scoring and subset selection as a core design dimension of visual token pruning. When it is left unexamined, gains from a score mapping can easily be credited to the selection rule or pruning method itself. Accounting for score spacing explicitly is thus essential for both designing effective pruning methods and evaluating them reliably.

\section{Preliminaries}
\label{sec:problem}

\subsection{Visual Token Pruning}
\label{sec:formulation}

Given $N$ visual tokens and a retention rate $\rho$, we retain $k=\max(1,\operatorname{round}(N\rho))$ visual tokens at LLM layer $\ell$, preserving their positions and keeping all text tokens.

\paragraph{Relevance.}
Here, we instantiate token importance with query-to-visual attention. For each visual token $i$, its raw score $a_i$ is the mean attention it receives at layer $\ell$ across question tokens and attention heads, forming $\mathbf{a}=(a_1,\dots,a_N)$. We then map $\mathbf{a}$ to relevance scores $r_i$, using Min--Max scaling as our reference mapping:
\begin{equation}
  r_i^{\mathrm{MM}} = \frac{a_i - \min(\mathbf{a})}{\max(\mathbf{a}) - \min(\mathbf{a})} \in [0,1].
  \label{eq:minmax}
\end{equation}
Under fixed tie breaking, top-$k$ selection retains the same tokens for any mapping that preserves the ranking and ties.

\paragraph{Visual diversity.}
To measure visual similarity, we normalize each visual token's input hidden state at layer $\ell$ to unit length, yielding a feature vector $\mathbf{f}_i \in \mathbb{R}^d$. The pairwise cosine similarities form the matrix $\mathbf{G} \in \mathbb{R}^{N\times N}$ with entries $G_{ij} = \mathbf{f}_i^\top \mathbf{f}_j$.

\subsection{Diversity-Aware Selection Rules}
\label{sec:rules}

\paragraph{Determinantal point process (DPP).}
A conditional DPP \citep{kulesza2012determinantal} represents each token by a quality-weighted feature vector $q_i \mathbf{f}_i$, where $q_i = \max(r_i, \varepsilon)$ with $\varepsilon = 10^{-6}$ avoids zero quality factors, and greedily builds a subset $A$ to maximize the squared volume at each step. Given $A$, let the residual $d_{i\mid A} \in [0,1]$ be the perpendicular distance from $\mathbf{f}_i$ to the subspace spanned by $\{\mathbf{f}_j : j \in A\}$. Intuitively, $d_{i\mid A}$ measures how distinct token $i$ is from $A$ (0 if it is redundant with $A$, and 1 if it is orthogonal to $A$). Adding token $i$ scales the spanned volume by $q_i d_{i\mid A}$, so for linearly independent selected features, greedy DPP selects
\begin{equation}
  i^* = \arg\max_{i \notin A} q_i^2 d_{i \mid A}^2.
  \label{eq:dpp}
\end{equation}
Since $d_{i\mid\emptyset}=1$, DPP first selects a token with maximal $q_i$.

\paragraph{Maximal marginal relevance (MMR).}
MMR \citep{carbonell1998use} uses $r_i$ directly and first selects a token with maximal $r_i$. At each subsequent step, it penalizes each remaining token $i \notin A$ by its maximum cosine similarity to the selected set $A$, defined as $s_{i\mid A}=\max_{j\in A}G_{ij}$, and selects
\begin{equation}
  i^* = \arg\max_{i \notin A}\; \bigl[(1-\alpha)\, r_i - \alpha\, s_{i \mid A}\bigr],
  \label{eq:mmr}
\end{equation}
where $\alpha \in [0,1]$ is the diversity weight. We set $\alpha=0.5$ by default \citep{tan2026idpruner,li2026echoprune}.

\begin{table*}[t]
  \caption{Power-law fits to attention scores across all visual token ranks. For each benchmark, we average the token count before pruning ($\bar N$), fitted decay exponent ($\hat\beta$), and goodness of fit ($R^2$) over inputs.}
  \label{tab:telemetry_full}
  \centering
  \small
  \setlength{\tabcolsep}{4pt}
  \begin{tabular*}{\textwidth}{@{\extracolsep{\fill}}lccccccccc@{}}
    \toprule
    \multirow{2}{*}[-2pt]{Model} & \multicolumn{3}{c}{ChartQA} & \multicolumn{3}{c}{DocVQA} & \multicolumn{3}{c}{VQAv2} \\
    \cmidrule(lr){2-4}\cmidrule(lr){5-7}\cmidrule(l){8-10}
    & $\bar N$ & $\hat\beta$ & $R^2$ & $\bar N$ & $\hat\beta$ & $R^2$ & $\bar N$ & $\hat\beta$ & $R^2$ \\
    \midrule
    Qwen2.5-VL-7B & 593 & 1.01 & 0.903 & 1,234 & 1.00 & 0.873 & 358 & 0.87 & 0.941 \\
    Qwen3-VL-8B & 444 & 0.86 & 0.890 & 941 & 0.91 & 0.891 & 274 & 0.86 & 0.915 \\
    InternVL3.5-8B & 1,697 & 1.17 & 0.873 & 1,732 & 1.12 & 0.833 & 1,657 & 1.09 & 0.911 \\
    LLaVA-NeXT-8B & 2,212 & 1.70 & 0.876 & 2,369 & 1.67 & 0.868 & 2,233 & 1.60 & 0.879 \\
    Qwen4-35B-A3B & 444 & 1.25 & 0.914 & 941 & 1.23 & 0.893 & 274 & 1.15 & 0.910 \\
    \bottomrule
  \end{tabular*}
\end{table*}

\section{How Score Spacing Shapes Visual Token Pruning}
\label{sec:method}

\subsection{How DPP and MMR Respond to Score Spacing}
\label{sec:spacing-selection}

Suppose token $i$ is more relevant than token $j$ but is less visually distinct. With the nonempty selected set $A$ and visual features fixed, residuals and similarities remain constant. According to \cref{eq:dpp,eq:mmr}, assuming positive residuals for DPP and $\alpha\in(0,1)$ for MMR, each rule strictly prefers $i$ to $j$ whenever
\begin{align}
  \text{DPP:}\quad & \left(\frac{q_i}{q_j}\right)^2
    > \left(\frac{d_{j\mid A}}{d_{i\mid A}}\right)^2, \label{eq:dpp_pref} \\[4pt]
  \text{MMR:}\quad & (1-\alpha)(r_i-r_j)
    > \alpha(s_{i\mid A}-s_{j\mid A}). \label{eq:mmr_pref}
\end{align}
Thus, DPP evaluates relevance advantage by the score ratio $q_i/q_j$, whereas MMR evaluates it by the score difference $r_i-r_j$. Consequently, whenever a rank-preserving mapping shrinks the ratio while widening the difference (or vice versa), it weakens token $i$'s advantage under one rule while strengthening it under the other.

\subsection{Uneven Score Spacing Under Min--Max}
\label{sec:distortion}

As illustrated in \cref{fig:teaser}(a), relevance scores can decrease sharply near the top of the ranking and become densely clustered farther down. We observe a similar pattern across all five models and three visual QA benchmarks. Such uneven spacing may affect both the score ratios used by DPP and the score differences used by MMR.

To quantify this decay, we sort each input's raw attention scores in descending order $a_{[1]} \ge \dots \ge a_{[N]}$ and fit a power law $a_{[m]} \propto m^{-\beta}$ over all ranks $m=1,\dots,N$. Across models and benchmarks, the mean fitted decay exponent $\hat\beta$ ranges from 0.86 to 1.70 and the mean log--log $R^2$ ranges from 0.833 to 0.941 (\cref{tab:telemetry_full}), showing that a power law captures the main decay trend.

Under a power law, Min--Max scores at ranks $m \ge N/2$ approach zero as $N$ grows. Two such scores can differ little in absolute terms even when one is several times the other. Since Min--Max maps the highest and lowest scores to 1 and 0, each score equals the sum of the adjacent gaps below it, and the mean gap is $1/(N-1)$. These properties yield two bounds for the same pair of tokens (\cref{app:proof_distortion}).

\begin{proposition}[Min--Max Scores Under Power-Law Attention]
  \label{prop:distortion}
  Let $a_{[m]}=C_N m^{-\beta}$ for $1\le m\le N$, with $N\ge4$, $C_N>0$, and $\beta>0$, and let $r_{[m]}^{\mathrm{MM}}$ be the unfloored Min--Max score at rank $m$. For ranks $1\le m<n<N$:
  \begin{enumerate}
    \setlength{\itemsep}{1pt}\setlength{\parskip}{0pt}
    \item[(i)] \emph{Score ratio.} For every such pair,
    \begin{equation}
      \frac{r_{[m]}^{\mathrm{MM}}}{r_{[n]}^{\mathrm{MM}}}>\frac{N-m}{N-n}.
      \label{eq:prop_ratio}
    \end{equation}
    \item[(ii)] \emph{Score difference.} Whenever $m\ge N/2$,
    \begin{equation}
      r_{[m]}^{\mathrm{MM}}-r_{[n]}^{\mathrm{MM}}<\frac{n-m}{N-1}.
      \label{eq:prop_diff}
    \end{equation}
  \end{enumerate}
\end{proposition}

\subsection{Even Score Spacing Under Midrank}
\label{sec:theory}

Given the uneven score spacing observed in real models, we ask how DPP and MMR would behave if relevance scores were evenly spaced while their ranking remained unchanged. To investigate this question, we compare Min--Max with Midrank on the same raw scores. While Min--Max preserves the relative sizes of the original score gaps, Midrank assigns evenly spaced scores in the absence of ties. For $N\ge2$, we rank tokens from highest to lowest raw score, starting at 1. We denote token $i$'s rank by $\operatorname{midrank}(a_i)$, giving tied tokens their average rank \citep{gibbons2010nonparametric}. Its Midrank score is
\begin{equation}
  r_i^{\mathrm{MR}} = \frac{N - \operatorname{midrank}(a_i)}{N - 1} \in [0, 1].
  \label{eq:midrank}
\end{equation}

For distinct scores, \cref{eq:midrank} assigns rank $m$ the score $r_{[m]}^{\mathrm{MR}}=(N-m)/(N-1)$. The right-hand sides of \cref{prop:distortion}(i) and (ii) are therefore exactly the score ratio and score difference under \Method{}.

Under this power law, switching to \Method{} therefore shrinks the score ratio ($r_{[m]}^{\mathrm{MR}}/r_{[n]}^{\mathrm{MR}} < r_{[m]}^{\mathrm{MM}}/r_{[n]}^{\mathrm{MM}}$) and widens the gap ($r_{[m]}^{\mathrm{MR}} - r_{[n]}^{\mathrm{MR}} > r_{[m]}^{\mathrm{MM}} - r_{[n]}^{\mathrm{MM}}$) for any pair of ranks $N/2\le m<n<N$. For a fixed selected set, the smaller ratio weakens the higher-ranked token's relevance advantage in DPP (above the floor $\varepsilon$), whereas the wider gap strengthens that advantage in MMR.

\subsection{How Score Spacing Can Reverse Token Choices}
\label{sec:first-choice}

These opposing changes can cause DPP and MMR to swap choices between the same two tokens. Consider four tokens with Min--Max scores $(1,0.12,0.02,0)$ and \Method{} scores $(1,2/3,1/3,0)$. Both rules select token 1 first, and the remaining tokens have cosine similarities $(0.98,0.80,1)$ to token 1. Token 4 visually duplicates token 1, leaving the more relevant token 2 and the more distinct token 3.

At the second step, token 2 beats token 3 in DPP whenever $(q_2/q_3)^2$ exceeds $d_{3\mid A}^2/d_{2\mid A}^2=(1-0.80^2)/(1-0.98^2)\approx9.09$, and in MMR (with $\alpha=0.5$) whenever $r_2-r_3$ exceeds $s_{2\mid A}-s_{3\mid A}=0.98-0.80=0.18$. Under Min--Max, DPP has $(q_2/q_3)^2=36>9.09$ and selects token 2, whereas MMR has $r_2-r_3=0.10<0.18$ and selects token 3. Under \Method{}, $(q_2/q_3)^2$ drops to $4<9.09$ while $r_2-r_3$ rises to $1/3>0.18$, so the two rules swap choices.

\paragraph{The first disagreement.}
In our example, switching to \Method{} leads DPP to select a less relevant token and MMR a more relevant one. To see when these shifts hold more generally, we examine the first step at which Min--Max and \Method{} select different tokens for the same rule. At this first disagreement, both runs still share the same $A$, so every candidate has the same residual in DPP or similarity penalty in MMR across both runs, isolating the effect of score spacing.

To study the first disagreement beyond the power-law model, we relax the power-law assumption and require only distinct scores whose adjacent gaps strictly decrease with rank. Without the power-law form, the ratio bound in \cref{prop:distortion}(i) still holds for DPP, whereas the gap bound in (ii) no longer holds automatically at ranks $m \ge N/2$ for MMR. Since \Method{} sets every adjacent gap to the mean $1/(N-1)$, it narrows Min--Max gaps above this mean and widens those below it, with the transition depending on the score distribution.

To locate this transition, let $g(m)=r_{[m]}^{\mathrm{MM}}-r_{[m]}^{\mathrm{MR}}$ be the score difference between mappings at rank $m$. Then $g(m)-g(m+1)$ equals the Min--Max gap between ranks $m$ and $m+1$ minus the constant \Method{} gap $1/(N-1)$. Because the Min--Max gaps strictly decrease, $g$ first decreases (where \Method{} narrows the gap) and then increases (where \Method{} widens it), with a possible tie at the minimum. The last minimizer $m^*=\max\arg\min_m g(m)$ marks this transition. In our four-token example, $m^*=2$, so \Method{} narrows the first gap but widens the gap between ranks 2 and 3, which is why MMR switches from token 3 to the more relevant token 2.

\begin{proposition}[Direction of the First Disagreement]
  \label{prop:divergence}
  Suppose $N\ge3$ raw scores are distinct and strictly convex in descending rank, so adjacent gaps strictly decrease. Let $m_v$ be token $v$'s rank, and let $i^*, j^*$ be the unique maximizers under Min--Max and \Method{} at the first disagreement.
  \begin{enumerate}
    \setlength{\itemsep}{1pt}\setlength{\parskip}{0pt}
    \item[(i)] \emph{DPP.} Assume no numerical fallback (\cref{app:impl}), positive residuals, and $r_v^{\mathrm{MM}},r_v^{\mathrm{MR}}>\varepsilon$ for $v\in\{i^*,j^*\}$. \Method{} selects a lower-ranked token with a larger residual, so $m_{j^*}>m_{i^*}$ and $d_{j^*\mid A}>d_{i^*\mid A}$.
    \item[(ii)] \emph{MMR.} For $\alpha\in(0,1)$, $g(m_{j^*})<g(m_{i^*})$, so no disagreement can occur if $m_{i^*}$ minimizes $g$. If $m_{i^*}<m^*$, then $m_{j^*}>m_{i^*}$ and $s_{j^*\mid A}<s_{i^*\mid A}$. If $m_{i^*}>m^*$, both inequalities reverse.
  \end{enumerate}
\end{proposition}

The distinction between score ratios and score differences leads to testable predictions about how each rule responds to changes in score spacing. At the first disagreement, \cref{prop:divergence} (proved in \cref{app:proof_divergence}) predicts that switching from Min--Max to \Method{} favors a lower-ranked token in DPP, whereas the direction of the shift in MMR depends on the rank of the original choice relative to $m^*$.

Beyond the first disagreement, differences in the selected sets can also affect DPP residuals and MMR similarity penalties. We therefore examine whether these predictions hold for real attention scores, whether the initial shifts persist in the final retained sets, and whether changing score spacing can reverse the performance ranking of DPP and MMR.

\section{Experiments}
\label{sec:exp}

\subsection{Experimental Setup}
\label{sec:protocol}

\paragraph{Models.}
We evaluate five models: Qwen2.5-VL-7B \citep{bai2025qwen2}, Qwen3-VL-8B \citep{bai2025qwen3}, InternVL3.5-8B \citep{wang2025internvl3}, LLaVA-NeXT-8B \citep{li2024llava}, and Qwen4-35B-A3B-FP8 \citep{qwen4-35ba3b}. Following standard early-layer pruning protocols \citep{chen2024image}, we prune visual tokens at layer 2 (zero-based) for the first four models. Because Qwen4 uses a hybrid architecture whose first sparse attention layer is layer 3, we prune it there. \Cref{app:c_depth} tests layer sensitivity.

\begin{figure*}[t]
  \centering
  \includegraphics[width=\textwidth]{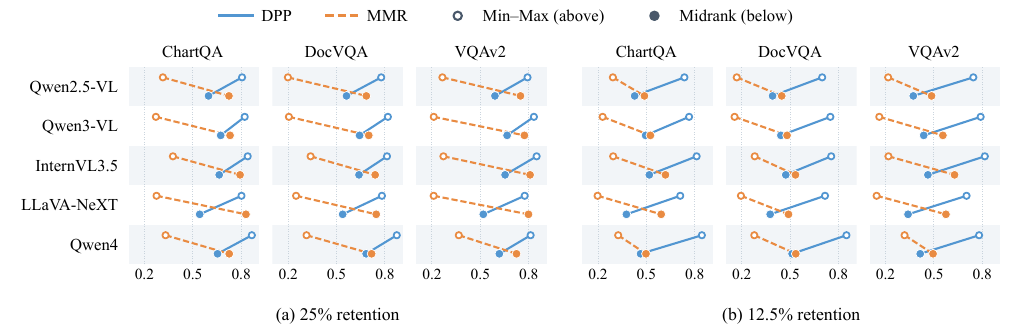}
  \caption{Mean Jaccard overlap between retained tokens and the top-$k$ most relevant tokens under Min--Max and Midrank. Switching to Midrank consistently lowers DPP's overlap and raises MMR's, flipping the higher-overlap rule from DPP to MMR.}
  \label{fig:jaccard_collapse}
\end{figure*}

\paragraph{Benchmarks.}
Our primary metric is the equally weighted mean of three benchmark scores, expressed as a percentage: ChartQA relaxed accuracy (2,500 test questions, 5\% tolerance) \citep{masry2022chartqa,lee2023pix2struct}, average normalized Levenshtein similarity (ANLS) on DocVQA validation (5,349 questions) \citep{mathew2021docvqa}, and joint accuracy on 2,000 stratified VQAv2 pairs (both answers correct) \citep{goyal2017making}. Since each pair poses the same question about two images with different correct answers, joint accuracy tests whether the model still distinguishes visual differences after pruning.

For generalization (\cref{sec:boundaries}), we also evaluate VQA consensus accuracy on TextVQA validation (5,000 questions) \citep{singh2019towards}, multiple-choice accuracy on AI2D test (3,088 questions) \citep{kembhavi2016diagram}, and yes/no accuracy on POPE test (9,000 questions) \citep{li2023evaluating}.

\paragraph{Protocol.}
We evaluate DPP and MMR under Min--Max and \Method{} at 25\% and 12.5\% retention. For each input and budget, all four configurations share the visual features, attention scores, prompt, and greedy decoding. Unless stated otherwise, we report pointwise 95\% confidence intervals (CIs) from 10,000 shared paired bootstrap resamples.

\subsection{From the First Disagreement to the Retained Set}
\label{sec:extensions}

\paragraph{The first disagreement.}
To test \cref{prop:divergence} on real attention scores, we trace each rule under Min--Max and \Method{} at layer 2 of Qwen2.5-VL across all 11,849 inputs from the three primary benchmarks (2,500 ChartQA, 5,349 DocVQA, and 4,000 VQAv2 inputs from the 2,000 pairs). For both rules, the two runs diverge on every input within the 12.5\% budget. Because 25\% retention extends the same greedy sequence, the first disagreement is identical.

DPP follows the predicted direction on every input, even though none has strictly decreasing score gaps throughout the ranking. At the first disagreement, \Method{} reduces the score ratio between the two differing choices ($i^*$ and $j^*$), allowing DPP to select the lower-ranked token with the larger residual. This shift occurs early, even among highly ranked tokens. The runs first disagree at step 2 on 91.7\% of inputs, and both tokens rank in the top 5\% on 95.5\%.

For MMR, \cref{prop:divergence}(ii) (lower-ranked before $m^*$, higher-ranked after) matches the shift direction on 11,848 of 11,849 inputs (\cref{app:impl}). In the sole exception, local non-convexity makes \Method{} widen the rank 14--19 gap despite $m^*=25$, shifting MMR from rank 19 to 14.

\paragraph{After the first disagreement.}
To assess whether the initial shifts persist beyond the first disagreement, we measure the Jaccard overlap between each retained set $S$ and the set $T$ of the $k$ most relevant tokens, defined as $|S\cap T|/|S\cup T|$. Higher overlap indicates that the retained set stays closer to top-$k$ relevance, whereas lower overlap reflects a stronger shift toward visual diversity. \Cref{fig:jaccard_collapse} shows the mean overlap for both selection rules across all five models.

In all cases, DPP yields lower mean overlap under \Method{} than under Min--Max. The first disagreement can drop at most 1 top-$k$ token, yet on Qwen2.5-VL the drop exceeds 1 on every input, with a median of 21 tokens at 12.5\% retention and 25 at 25\%. These larger drops show that later choices consistently reinforce DPP's initial shift away from top-$k$ relevance.

For MMR, \Method{} increases mean top-$k$ overlap across all five models. On Qwen2.5-VL, \Method{} initially picks a lower-ranked token on 79.80\% of inputs (where the Min--Max choice lies before $m^*$), but both tokens almost always belong to the top-$k$ set. Afterward, \Method{} picks a higher-attention token than Min--Max on a median 72.55\% (12.5\% retention) and 75.00\% (25\%) of steps, finishing with higher overlap on 97.93\% and 99.98\% of these inputs. Since the selected sets diverge after the first disagreement, later steps reflect both score spacing and earlier choices.

Overall, the initial shift persists in DPP but typically reverses in MMR. Because sets with equal top-$k$ overlap can still differ in tokens, we next compare the retained sets directly.

\paragraph{Token replacement rate.}
For each input, let $S_{\mathrm{MM}}$ and $S_{\mathrm{MR}}$ denote the $k$ tokens retained by the same rule under Min--Max and \Method{}, respectively. The rate is
\begin{equation}
 R = 1-\frac{|S_{\mathrm{MM}}\cap S_{\mathrm{MR}}|}{k}.
 \label{eq:replaced}
\end{equation}

\begin{table}[t]
  \caption{Percentage of retained tokens replaced when switching from Min--Max to Midrank.}
  \label{tab:replaced}
  \centering
  \footnotesize
  \setlength{\tabcolsep}{1pt}
  \begin{tabular*}{\columnwidth}{@{\extracolsep{\fill}}lcccc@{}}
    \toprule
    \multirow{2}{*}[-2.4pt]{Model} & \multicolumn{2}{c}{DPP} & \multicolumn{2}{c}{MMR} \\
    \cmidrule(lr){2-3}\cmidrule(l){4-5}
    & 25\% & 12.5\% & 25\% & 12.5\% \\
    \midrule
    Qwen2.5-VL-7B & 16.48 & 30.35 & 52.40 & 54.08 \\
    Qwen3-VL-8B & 12.01 & 26.45 & 57.41 & 61.84 \\
    InternVL3.5-8B & 12.87 & 25.15 & 44.23 & 49.25 \\
    LLaVA-NeXT-8B & 19.48 & 32.59 & 53.75 & 57.27 \\
    Qwen4-35B-A3B & 14.42 & 29.66 & 43.33 & 47.23 \\
    \midrule
    Avg. & 15.05 & 28.84 & 50.22 & 53.93 \\
    \bottomrule
  \end{tabular*}
\end{table}

\Cref{tab:replaced} reports the equally weighted mean replacement rate across the three benchmarks. Even with relevance rankings unchanged, switching from Min--Max to \Method{} replaces an average of 15--29\% of DPP's retained tokens and 50--54\% of MMR's across the two budgets. Therefore, comparing rules under different score mappings conflates the choice of rule with the choice of mapping.

\paragraph{Reversing the overlap ordering.}
Beyond replacing a large fraction of retained tokens, switching score mappings also reverses which rule achieves higher mean top-$k$ overlap. In all cases, DPP leads under Min--Max, whereas MMR leads under \Method{} (\cref{fig:jaccard_collapse}).

A post hoc check confirms this pattern per input across all ten model--budget settings: on 95.92\% of the 11,849 inputs, \Method{} lowers DPP's top-$k$ overlap and raises MMR's in every setting, and on 58.15\% it reverses which rule leads.

\subsection{From Token Selection to Downstream Performance}
\label{sec:main_results}

\Cref{tab:shared_summary} shows that switching from Min--Max to \Method{} can reverse the performance ranking of DPP and MMR across the three benchmarks. At 25\% retention, DPP overtakes MMR on Qwen3-VL. On LLaVA-NeXT at 25\%, both rules improve, but MMR gains enough to overtake DPP.

To quantify these changes, let $\Delta_c$ denote the mean DPP score minus the mean MMR score under mapping $c$ for each model and budget. A sign change in $\Delta_c$ indicates a reversal in the observed ranking. We measure the interaction between the selection rule and the score mapping as
\begin{equation}
 I = \Delta_{\mathrm{Midrank}} - \Delta_{\mathrm{MinMax}}.
 \label{eq:interaction}
\end{equation}
A positive $I$ indicates a shift in favor of DPP, and a negative $I$ a shift in favor of MMR.

\begin{table}[t]
  \caption{Mean scores (\%) across three benchmarks (all baselines in \cref{app:primary}). Bold marks the higher score between DPP and MMR within each row and retention rate.}
  \label{tab:shared_summary}
  \centering
  \small
  \setlength{\tabcolsep}{1.5pt}
  \begin{tabular*}{\columnwidth}{@{\extracolsep{\fill}}llcccc@{}}
    \toprule
    \multirow{2}{*}[-2.4pt]{Model} & \multirow{2}{*}[-2.4pt]{Score map} & \multicolumn{2}{c}{25\%} & \multicolumn{2}{c}{12.5\%} \\
    \cmidrule(lr){3-4}\cmidrule(l){5-6}
    & & DPP & MMR & DPP & MMR \\
    \midrule
    \multirow{2}{*}{Qwen2.5-VL-7B} & Min--Max & 69.16 & \textbf{69.52} & 54.84 & \textbf{55.62} \\
     & \Method{} & \textbf{71.75} & 71.58 & \textbf{60.60} & 60.24 \\
    \submidrule
    \multirow{2}{*}{Qwen3-VL-8B} & Min--Max & 59.37 & \textbf{64.32} & 42.42 & \textbf{47.16} \\
     & \Method{} & \textbf{62.07} & 60.64 & \textbf{48.39} & 47.01 \\
    \submidrule
    \multirow{2}{*}{InternVL3.5-8B} & Min--Max & \textbf{70.98} & 67.19 & \textbf{54.48} & 52.73 \\
     & \Method{} & 70.86 & \textbf{71.18} & 56.51 & \textbf{56.96} \\
    \submidrule
    \multirow{2}{*}{LLaVA-NeXT-8B} & Min--Max & \textbf{62.05} & 60.35 & \textbf{52.32} & 51.90 \\
     & \Method{} & 63.26 & \textbf{64.42} & \textbf{55.27} & 53.13 \\
    \submidrule
    \multirow{2}{*}{Qwen4-35B-A3B} & Min--Max & \textbf{66.33} & 64.84 & \textbf{51.81} & 49.83 \\
     & \Method{} & \textbf{67.49} & 67.31 & 53.35 & \textbf{53.64} \\
    \bottomrule
  \end{tabular*}
\end{table}

\begin{figure}[t]
  \centering
  \includegraphics[width=\columnwidth]{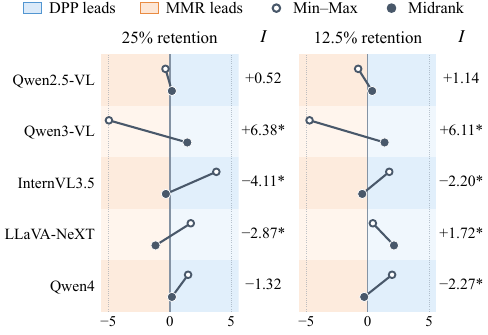}
  \caption{Performance gaps (DPP minus MMR, percentage points) under Min--Max and Midrank. Asterisks ($^*$) mark Bonferroni-significant shifts $I$ (99.5\% CIs excluding zero).}
  \label{fig:gaps}
\end{figure}

In \cref{fig:gaps}, the lines cross zero in eight of the ten model--budget settings, indicating a performance reversal. Values of $I$ with $^*$ mark the seven settings in which the performance gap changes significantly. In three settings (in both directions), the 95\% gap CIs lie on opposite sides of zero (\cref{app:interaction}).

Although \Method{} always shifts DPP away from top-$k$ relevance and MMR toward it (\cref{sec:extensions}), the interaction $I$ moves in both directions depending on which signal matters more for a given model and budget. Across all ten settings, $I>0$ whenever diversity-only DivPrune outperforms attention-only Top-$k$, and $I<0$ whenever Top-$k$ leads DivPrune (\cref{app:primary}).

A ranking reversal can occur without a significant shift $I$, and vice versa. On Qwen2.5-VL at 25\% retention, the ranking reverses even though $I$ is not significant. Conversely, on LLaVA-NeXT at 12.5\% retention, DPP significantly extends its lead over MMR without reversing the ranking.

Overall, switching from Min--Max to \Method{} reverses the lead in both directions, depending on whether diversity-oriented or attention-focused pruning helps more. Even with identical rankings, features, and budgets, \emph{the apparent advantage of a selection rule can depend on how relevance scores are spaced.}

\subsection{Generalization and Sensitivity}
\label{sec:boundaries}

We next test whether these spacing effects generalize beyond our main setup, using Qwen2.5-VL-7B at 12.5\% retention unless stated otherwise.

\begin{table}[t]
  \caption{Mean scores (\%) across three benchmarks for rank-based power mappings $(r^{\mathrm{MR}})^p$ ($p\in\{0.5, 1, 2\}$). The gap is DPP minus MMR in percentage points.}
  \label{tab:dpp_cal}
  \centering
  \footnotesize
  \setlength{\tabcolsep}{2pt}
  \begin{tabular*}{\columnwidth}{@{\extracolsep{\fill}}lccc@{}}
    \toprule
    Mapping & DPP & MMR & Gap (95\% CI) \\
    \midrule
    $(r^{\mathrm{MR}})^{0.5}$ & 59.59 & 61.18 & \textminus{}1.59 [\textminus{}2.33, \textminus{}0.85] \\
    $r^{\mathrm{MR}}$ & 60.60 & 60.24 & +0.36 [\textminus{}0.33, +1.06] \\
    $(r^{\mathrm{MR}})^2$ & 58.68 & 57.70 & +0.98 [+0.36, +1.59] \\
    \bottomrule
  \end{tabular*}
\end{table}

\paragraph{Rank-based score spacing.}
Min--Max retains raw score magnitudes, whereas \Method{} discards them and uses ranks alone. To rule out that our reversals stem from discarding raw magnitudes rather than changing spacing, we vary spacing within rank-only mappings via $(r_i^{\mathrm{MR}})^p$ for $p\in\{0.5, 1, 2\}$ (\cref{tab:dpp_cal}). Concave scaling ($p=0.5$) compresses positive score ratios and widens gaps near the bottom of the ranking, whereas convex scaling ($p=2$) expands ratios and concentrates gaps near the top, while all three mappings preserve the exact same ranking and ties.

At $p=1$, neither rule has a statistically significant advantage. Yet MMR significantly leads at $p=0.5$, whereas DPP significantly leads at $p=2$. This shift of 2.57 percentage points in the performance gap (CI \mbox{[1.65, 3.49]}) confirms that score spacing alone can reverse the lead even among purely rank-based mappings.

\paragraph{Another selection rule.}
We extend the comparison to SCOPE \citep{deng2025scope}, which measures diversity through visual coverage. SCOPE multiplies each candidate's relevance by the additional visual coverage it provides, favoring tokens that represent parts of the image poorly covered by the current selection.

\begin{table}[t]
  \caption{SCOPE score and its lead over DPP and MMR (\%, three-benchmark mean). The change is \Method{} minus Min--Max in percentage points.}
  \label{tab:spacing_sweep}
  \centering
  \footnotesize
  \setlength{\tabcolsep}{2pt}
  \begin{tabular*}{\columnwidth}{@{\extracolsep{\fill}}lccc@{}}
    \toprule
    Quantity & Min--Max & \Method{} & Change (95\% CI) \\
    \midrule
    SCOPE score & 63.54 & 62.00 & \textminus{}1.54 [\textminus{}2.39, \textminus{}0.71] \\
    \submidrule
    SCOPE \textminus{} DPP & +8.70 & +1.40 & \textminus{}7.30 [\textminus{}8.44, \textminus{}6.17] \\
    SCOPE \textminus{} MMR & +7.92 & +1.76 & \textminus{}6.16 [\textminus{}7.46, \textminus{}4.86] \\
    \bottomrule
  \end{tabular*}
\end{table}

We evaluate all three rules with identical visual features, attention scores, and pruning budgets (\cref{tab:spacing_sweep}). While switching from Min--Max to \Method{} improves DPP and MMR (\cref{tab:shared_summary}), it lowers SCOPE, showing that the better score mapping depends on the selection rule. SCOPE remains first under both mappings, yet \Method{} shrinks its lead by more than three quarters, from 8.70 to 1.40 percentage points over DPP and from 7.92 to 1.76 over MMR. This shows that even without reversing the winner, score spacing can substantially alter how large a rule's advantage appears.

\begin{table}[t]
  \caption{Scores (\%) on three additional benchmarks. The gap is DPP minus MMR in percentage points.}
  \label{tab:extra_benchmarks}
  \centering
  \footnotesize
  \setlength{\tabcolsep}{1.5pt}
  \begin{tabular*}{\columnwidth}{@{\extracolsep{\fill}}llccc@{}}
    \toprule
    Benchmark & Score map & DPP & MMR & Gap (95\% CI) \\
    \midrule
    \multirow{2}{*}{TextVQA} & Min--Max & 80.10 & 75.90 & +4.20 [+3.38, +5.00] \\
     & \Method{} & 79.45 & 80.20 & \textminus{}0.75 [\textminus{}1.38, \textminus{}0.12] \\
    \submidrule
    \multirow{2}{*}{AI2D} & Min--Max & 75.36 & 76.55 & \textminus{}1.19 [\textminus{}2.40, +0.00] \\
     & \Method{} & 76.59 & 76.65 & \textminus{}0.06 [\textminus{}1.04, +0.91] \\
    \submidrule
    \multirow{2}{*}{POPE} & Min--Max & 83.09 & 83.88 & \textminus{}0.79 [\textminus{}1.28, \textminus{}0.30] \\
     & \Method{} & 84.31 & 83.81 & +0.50 [+0.19, +0.81] \\
    \bottomrule
  \end{tabular*}
\end{table}

\paragraph{Additional benchmarks.}
We also evaluate three additional benchmarks covering scene-text reading (TextVQA), science diagrams (AI2D), and object hallucination (POPE) (\cref{tab:extra_benchmarks}). Switching to \Method{} nearly closes the gap on AI2D and reverses the ranking on TextVQA and POPE, with opposite-sided 95\% CIs on both. On TextVQA, MMR gains substantially and overtakes DPP, whereas on POPE, DPP improves and overtakes MMR. Therefore, even with a fixed model and budget, the same spacing change can reverse the winning rule in opposite directions across tasks.

\paragraph{Weight, layer, and scorer sensitivity.}
To check whether our findings are artifacts of fixed hyperparameters, pruning depth, or scorer choice, we run three additional ablations (\cref{app:additional}). First, tuning MMR's diversity weight $\alpha$ cannot replace changing score spacing: $\alpha$ reweights all score differences uniformly, rather than shrinking large top gaps while widening small lower-rank ones. Across nine tested weights, Min--Max and \Method{} reach different peak scores at different weights. Second, spacing reversals are not specific to layer 2: they persist across pruning layers on Qwen2.5-VL and around Qwen3-VL's DeepStack injections. Third, spacing sensitivity depends on the relevance scorer: FastV's layer-1 attention reproduces large gains and reversals across benchmarks, whereas HAWK's head-weighted layer-0 scores show minimal change and no reversal.

\subsection{Comparing Selection Rules in Practice}
\label{sec:practice}

To compare the impact of score spacing with that of rule choice, we compute the mean absolute score change across all five models when switching either factor (\cref{tab:change_size}). At each budget, we compare Min--Max with \Method{} (rule fixed) and DPP with MMR (mapping fixed).

\begin{table}[t]
  \caption{Mean absolute changes (percentage points) from switching mappings or rules. Overall averages the three benchmark scores before taking absolute differences.}
  \label{tab:change_size}
  \centering
  \footnotesize
  \begin{tabular*}{\columnwidth}{@{\extracolsep{\fill}}lcccc@{}}
    \toprule
    \multirow{2}{*}[-2.4pt]{Benchmark} & \multicolumn{2}{c}{25\% retention} & \multicolumn{2}{c}{12.5\% retention} \\
    \cmidrule(lr){2-3}\cmidrule(l){4-5}
     & Mapping & Rule & Mapping & Rule \\
    \midrule
    ChartQA & 3.00 & 2.49 & 3.52 & 2.70 \\
    DocVQA & 3.61 & 2.89 & 5.10 & 2.13 \\
    VQAv2 & 1.21 & 1.00 & 2.59 & 2.29 \\
    \midrule
    Overall & 2.41 & 1.55 & 3.23 & 1.43 \\
    \bottomrule
  \end{tabular*}
\end{table}

At both budgets, switching score mappings produces a larger mean absolute change than switching selection rules on each of the three benchmarks. Overall, the difference is 0.86 percentage points at 25\% retention (CI \mbox{[0.60, 1.05]}) and 1.80 at 12.5\% retention (CI \mbox{[1.46, 2.13]}).

Because score spacing can shift performance more than rule choice, pruning comparisons face two pitfalls. First, fixing all rules to one default such as Min--Max can flip the winner or exaggerate a rule's lead, as when \Method{} cuts SCOPE's lead by over three quarters (\cref{tab:spacing_sweep}). Second, pairing a new rule with a custom mapping (e.g., clipping, or power, exponential, and rank mappings) while leaving baselines on Min--Max mixes rule design with spacing, making it unclear what drove the gain.

No single mapping is best across all rules and models. \Method{} lowers SCOPE and degrades MMR on Qwen3-VL at 25\% retention, where MMR with Min--Max reaches the highest mean of the four configurations (\cref{tab:shared_summary}). Score spacing should therefore be treated as an explicit experimental variable rather than an implicit default.

\paragraph{Comparing rules.}
Evaluate competing selection rules across the same set of mappings (e.g., Min--Max and \Method{}) with inputs, budgets, and rule parameters fixed, and check whether the winner holds across mappings. If a new method adds a custom mapping, ablate it separately by also testing baselines under that mapping.

\paragraph{Choosing a configuration.}
Since no single mapping works best across all rules and models, select each rule's score mapping on validation data rather than fixing a default, and report final performance on held-out test data.

\section{Related Work}
\label{sec:related}

\paragraph{Visual token pruning.}
Visual token pruning lowers inference cost through four main design choices. Methods differ in where and when they prune, from early LLM layers to crop-level budgets and dynamic updates during reasoning \citep{chen2024image,zou2025don,xu2026visionpulse}. They also differ in importance scoring via attention or head-weighted query--key scores \citep{xing2025conical,ye2025fit,zhu2026hawk}, redundancy filtering via diversity or similarity \citep{alvar2025divprune,wen2025stop,zhang2025beyonda,baek2026agilepruner}, and how discarded tokens are handled through recycling or merging \citep{zhang2025sparsevlm,yang2025visionzip}.

\paragraph{Importance--diversity selection rules.}
To balance importance with visual diversity, recent pruners mainly use three families of selection rules. DPP-based rules maximize quality-weighted visual diversity \citep{zhang2025beyond,zhu2026robustpruner}, MMR variants penalize visual redundancy \citep{wang2026posprune,tan2026idpruner,li2026echoprune,lee2026iwp}, and coverage rules such as SCOPE maximize visual coverage \citep{deng2025scope,dong2026mmtok,zhu2026who}. Because these methods differ in scorers and pipelines, isolating the selection rule is difficult, though IDPruner compares DPP and MMR on a shared learned scorer \citep{tan2026idpruner}.

\paragraph{Score mappings.}
Existing pruning methods transform raw importance scores in several ways, including Min--Max scaling \citep{zhang2025beyond,tan2026idpruner}, evenly spaced rank mapping \citep{yang2026diprune}, outlier clipping \citep{liu2026crisprune}, power scaling \citep{deng2025scope}, and exponential mappings \citep{zhang2025beyond,zhu2026who,wang2026glance}. In Glance-ETD, tuning an exponential mapping for DPP nearly closes its gap to evidence-tempered selection on the same scorer \citep{wang2026glance}. Rather than tuning a mapping for one method, we apply identical rank-preserving mappings across competing rules, showing that score spacing alone can shift DPP and MMR in opposite directions and reverse which rule performs better.

\section{Conclusion}
\label{sec:conclusion}

Changing only score spacing, while preserving token rankings, can substantially alter diversity-aware visual token pruning. Because DPP relies on score ratios whereas MMR relies on score differences, switching from Min--Max to \Method{} can shift them in opposite directions on attention scores that drop sharply and cluster near zero. Across our experiments, changing score spacing shifts downstream performance more than switching rules and reverses which rule leads in both directions. Score spacing is therefore a core design dimension alongside token scoring and subset selection, and should be treated explicitly when designing or evaluating pruning methods.

\paragraph{Limitations.}
Our theoretical analysis covers only the first disagreement between score mappings. Afterward, differences in the selected sets can alter DPP residuals and MMR similarity penalties. Our main experiments compare selection rules under a shared scoring pipeline with fixed rule parameters. The rankings may therefore differ from those obtained with independently tuned configurations or complete pruning methods that use different scoring pipelines.

\newpage
\ifdefined\ispreprint\else
\section*{AI Disclosure Statement}
We used large language models (LLMs) during the preparation of this work to assist with experiment and analysis code, literature checking, and manuscript editing. All AI-assisted outputs were reviewed and verified by the authors, who take full responsibility for the entire content of the paper.

\section*{Impact Statement}
This paper presents work whose goal is to advance the field of machine learning. There are many potential societal consequences of our work, none of which we feel must be specifically highlighted here.
\fi

\bibliography{refs}
\bibliographystyle{icml2027}

\appendix
\onecolumn
\makeatletter\setlength{\@fptop}{0pt}\setlength{\@fpsep}{18pt}\makeatother

\section{Theoretical Analysis}
\label{app:proofs}

\subsection{Min--Max Scores Under Power-Law Attention}
\label{app:proof_distortion}

\begin{proof}[Proof of \cref{prop:distortion}]
Min--Max scaling gives $r_{[t]}^{\mathrm{MM}}=(t^{-\beta}-N^{-\beta})/(1-N^{-\beta})$ for $1\le t\le N$. Write $\Delta_t=r_{[t]}^{\mathrm{MM}}-r_{[t+1]}^{\mathrm{MM}}$ for the gap between successive ranks. These gaps are the values at integer ranks of
\begin{equation}
  f(x)=\frac{x^{-\beta}-(x+1)^{-\beta}}{1-N^{-\beta}},\qquad 1\le x\le N-1.
\end{equation}
For $\beta>0$, differentiating gives $f'(x)<0$ and $f''(x)>0$. Thus the gaps strictly decrease, and $f$ is strictly convex.

\emph{Part (i). Score ratio.}
Every gap between ranks $m$ and $n$ exceeds every gap from $n$ onward. Comparing their means and using $r_{[N]}^{\mathrm{MM}}=0$ gives
\begin{equation}
 \frac{r_{[m]}^{\mathrm{MM}}-r_{[n]}^{\mathrm{MM}}}{n-m}
 =\frac{1}{n-m}\sum_{t=m}^{n-1}\Delta_t
 >\frac{1}{N-n}\sum_{t=n}^{N-1}\Delta_t
 =\frac{r_{[n]}^{\mathrm{MM}}}{N-n}.
\end{equation}
Rearranging gives $r_{[m]}^{\mathrm{MM}}/(N-m)>r_{[n]}^{\mathrm{MM}}/(N-n)$, or equivalently $r_{[m]}^{\mathrm{MM}}/r_{[n]}^{\mathrm{MM}}>(N-m)/(N-n)$. Thus the mean gap from rank $m$ to the last rank, $r_{[m]}^{\mathrm{MM}}/(N-m)$, strictly decreases with $m<N$. This argument requires only strictly decreasing positive gaps.

\emph{Part (ii). Score difference.}
The mean of the gap indices $1,\ldots,N-1$ is $N/2$. By strict convexity and Jensen's inequality,
\begin{equation}
  f(N/2)<\frac{1}{N-1}\sum_{t=1}^{N-1} f(t)
          =\frac{r_{[1]}^{\mathrm{MM}}-r_{[N]}^{\mathrm{MM}}}{N-1}=\frac{1}{N-1}.
\end{equation}
If $m\ge N/2$, then $\Delta_t\le f(N/2)$ for $m\le t<n$ because $f$ decreases. Summing these $n-m$ gaps gives $r_{[m]}^{\mathrm{MM}}-r_{[n]}^{\mathrm{MM}}<(n-m)/(N-1)$.
\end{proof}

\subsection{Direction of the First Disagreement}
\label{app:proof_divergence}

\begin{proof}[Proof of \cref{prop:divergence}]
Let $i=i^*$ and $j=j^*$ be the Min--Max and \Method{} choices. Both runs share the selected set $A$, so each candidate has the same residual or similarity penalty in both runs.

\emph{Part (i). DPP.}
Neither candidate reaches the floor. Comparing the gains in \cref{eq:dpp} under the two mappings and using the positive residuals gives
\begin{equation}
 \left(\frac{r_i^{\mathrm{MR}}}{r_j^{\mathrm{MR}}}\right)^2
 < \frac{d_{j\mid A}^2}{d_{i\mid A}^2}
 < \left(\frac{r_i^{\mathrm{MM}}}{r_j^{\mathrm{MM}}}\right)^2.
 \label{eq:dpp_div}
\end{equation}
It follows that $r_i^{\mathrm{MM}}/r_i^{\mathrm{MR}}>r_j^{\mathrm{MM}}/r_j^{\mathrm{MR}}$. For $m<N$,
\begin{equation}
 \frac{r_{[m]}^{\mathrm{MM}}}{r_{[m]}^{\mathrm{MR}}}
 =(N-1)\frac{r_{[m]}^{\mathrm{MM}}}{N-m}.
\end{equation}
As shown in the proof of \cref{prop:distortion}(i) (\cref{app:proof_distortion}), the mean gap $r_{[m]}^{\mathrm{MM}}/(N-m)$ strictly decreases with $m$ whenever the adjacent gaps strictly decrease. Hence $m_i<m_j$. Since $r_i^{\mathrm{MR}}>r_j^{\mathrm{MR}}$, the left inequality in \cref{eq:dpp_div} gives $d_{j\mid A}>d_{i\mid A}$.

\emph{Part (ii). MMR.}
Let $\lambda=\alpha/(1-\alpha)>0$. Strictly preferring $i$ under Min--Max and $j$ under \Method{} in \cref{eq:mmr} gives
\begin{equation}
 \frac{r_j^{\mathrm{MM}}-r_i^{\mathrm{MM}}}{\lambda}
 <s_{j\mid A}-s_{i\mid A}<
 \frac{r_j^{\mathrm{MR}}-r_i^{\mathrm{MR}}}{\lambda}.
\end{equation}
Thus $g(m_j)<g(m_i)$, so $m_i$ cannot minimize $g$. The successive differences
\begin{equation}
 g(m+1)-g(m)=\frac{1}{N-1}-(r_{[m]}^{\mathrm{MM}}-r_{[m+1]}^{\mathrm{MM}})
\end{equation}
increase strictly with $m$. Since $g(1)=g(N)=0$, the minimum occurs at one interior rank or two adjacent interior ranks. Let $m^*$ be the last minimizing rank.

If $m_i<m^*$, every rank $m\le m_i$ has $g(m)\ge g(m_i)$. Thus $m_j>m_i$, and the upper bound on the similarity difference gives $s_{j\mid A}<s_{i\mid A}$. If $m_i>m^*$, every rank $m\ge m_i$ has $g(m)\ge g(m_i)$. Thus $m_j<m_i$, and the lower bound gives $s_{j\mid A}>s_{i\mid A}$.
\end{proof}

\subsection{Derivation of the Greedy DPP Rule}
\label{app:dpp_geometry}

For the DPP kernel $\mathbf K=\operatorname{diag}(\mathbf q)\mathbf G\operatorname{diag}(\mathbf q)$ with $\mathbf q=(q_1,\dots,q_N)$, the determinant of the principal submatrix $\mathbf K_A$ is the squared volume spanned by the selected quality-weighted features \citep{kulesza2012determinantal}. When the selected features are linearly independent, $\mathbf G_{AA}$ is invertible. The projection coefficients of candidate $i$ solve $\mathbf G_{AA}\mathbf c=\mathbf G_{Ai}$, so the squared residual is $d_{i\mid A}^2=G_{ii}-\mathbf G_{iA}\mathbf G_{AA}^{-1}\mathbf G_{Ai}$.

The factors $q_j^2$ ($j\in A$) cancel in the determinant ratio, and the Schur complement of $\mathbf G_{AA}$ gives \citep{chen2018fast}
\begin{equation}
 \frac{\det(\mathbf K_{A\cup\{i\}})}{\det(\mathbf K_A)}
 =q_i^2\bigl(G_{ii}-\mathbf G_{iA}\mathbf G_{AA}^{-1}\mathbf G_{Ai}\bigr)
 =q_i^2d_{i\mid A}^2.
\end{equation}
For $A=\emptyset$, the empty determinant is one and each unit feature has residual one. Since $q_i d_{i\mid A}\ge0$, maximizing $q_i d_{i\mid A}$ or its square in \cref{eq:dpp} gives the same choices in exact arithmetic with fixed tie breaking and no fallback.

\clearpage
\section{Experimental Details}
\label{app:impl}

\paragraph{Shared inputs.}
We average causal attention to each visual token over heads and up to 32 evenly spaced question tokens, excluding formatting instructions. Both rules and mappings use the same question positions, attention mask, and unit-normalized visual states at the pruning layer. Qwen4 uses direct answers and sparse attention.

\paragraph{First MMR disagreement and tied ranks.}
For the comparison with $m^*$ in \cref{sec:extensions}, we use the last rank in each tie group, while \Method{} scores use average ranks. On Qwen2.5-VL (11,849 inputs), the Min--Max choice precedes $m^*$ on 9,456 inputs, predicting a lower-ranked \Method{} choice (9,455 of 9,456 match), and follows $m^*$ on 2,393 inputs, predicting a higher-ranked choice (all 2,393 match).

\paragraph{DPP fallback.}
We break ties by the smallest index. Under both mappings, if the largest remaining Cholesky gain estimate \citep{chen2018fast} falls to $10^{-10}$ or below, we select the remaining token with the largest $q_i$ and skip the projection update. This safeguard depends on absolute scale. \Cref{app:interaction} assesses its effect.

\paragraph{Evaluation.}
We use greedy decoding with a maximum of 24 new tokens. We sample 2,000 VQAv2 pairs with at least 7/10 annotator agreement (40\% other, 30\% number, 30\% yes/no, seed 42), requiring both normalized answers to match their multiple-choice or majority references. On ChartQA, we convert percentages to fractions, allow 5\% relative error for nonzero numeric targets, and require exact match after trimming and case folding otherwise. DocVQA uses the best score over nonempty references, assigning $1-d$ for normalized edit distance $d<0.5$ and zero otherwise.

For \cref{tab:extra_benchmarks}, we compute paired bootstrap intervals by resampling questions per benchmark. Because POPE's 9,000 questions come from 500 shared images (18 per image), image-clustered resampling widens its single-mapping 95\% CIs to \mbox{[\textminus{}1.62, +0.03]} (Min--Max) and \mbox{[\textminus{}0.02, +1.02]} (\Method{}), while the gap shift \mbox{$I=+1.29$} remains above zero (\mbox{[+0.28, +2.30]}).

\clearpage
\section{Downstream Performance}
\label{app:compat}

\subsection{Benchmark Scores and Baselines}
\label{app:primary}

\Cref{tab:per_benchmark} reports the individual benchmark scores behind the means in \cref{tab:shared_summary}, alongside unpruned inference and reference pruning methods. The last four rows for each model compare DPP and MMR under both mappings with shared inputs.

Top-$k$ ranks tokens by the same attention scores used by DPP and MMR. In our evaluation, FastV \citep{chen2024image} uses layer-1 last-token attention, DivPrune \citep{alvar2025divprune} uses distances between layer-0 visual embeddings, and DART \citep{wen2025stop} selects pivots by layer-1 key norms. For CDPruner \citep{zhang2025beyond}, we apply Min--Max DPP to layer-0 visual--query cosine similarity in the LLM. For AgilePruner \citep{baek2026agilepruner}, we apply its effective-rank threshold and fill remaining slots by attention rank. Our adaptation uses the LLM's visual hidden states and question-to-visual attention at the pruning layer.

\begin{table}[tp]
  \caption{Benchmark scores (\%). Gray text denotes unpruned inference. Bold marks the best pruned score in each column for each model.}
  \label{tab:per_benchmark}
  \centering
  \footnotesize
  \setlength{\tabcolsep}{5pt}
  \begin{tabularx}{\textwidth}{lXccc>{\columncolor{avgcol}}cccc>{\columncolor{avgcol}}c}
    \toprule
    \multirow{2}{*}[-2pt]{Model} & \multirow{2}{*}[-2pt]{Configuration} & \multicolumn{4}{c}{25\% retention} & \multicolumn{4}{c}{12.5\% retention} \\
    \cmidrule(lr){3-6}\cmidrule(l){7-10}
    & & ChartQA & DocVQA & VQAv2 & \cellcolor{white}Avg. & ChartQA & DocVQA & VQAv2 & \cellcolor{white}Avg. \\
    \midrule
    \multirow{11}{*}{Qwen2.5-VL-7B}
      & \textcolor{gray}{Full} & \textcolor{gray}{78.96} & \textcolor{gray}{94.21} & \textcolor{gray}{82.15} & \textcolor{gray}{85.11} & \textcolor{gray}{78.96} & \textcolor{gray}{94.21} & \textcolor{gray}{82.15} & \textcolor{gray}{85.11} \\
      & FastV & 64.56 & 68.85 & 67.05 & 66.82 & 48.40 & 38.48 & 49.80 & 45.56 \\
      & DivPrune & 60.80 & 72.70 & 69.00 & 67.50 & 45.36 & 52.50 & 59.75 & 52.54 \\
      & DART & 48.24 & 47.11 & 67.30 & 54.22 & 33.80 & 27.98 & 53.55 & 38.44 \\
      & CDPruner & 40.96 & 59.28 & 64.75 & 55.00 & 28.28 & 40.49 & 55.25 & 41.34 \\
      & AgilePruner & \textbf{67.92} & \textbf{80.28} & \textbf{72.65} & \textbf{73.62} & 54.88 & 60.28 & 63.65 & 59.60 \\
      & Top-$k$ & 61.60 & 64.07 & 69.25 & 64.97 & 45.24 & 44.71 & 53.35 & 47.77 \\
      \subcmidrule{2-10}
      & DPP + Min--Max & 64.36 & 72.03 & 71.10 & 69.16 & 51.04 & 54.44 & 59.05 & 54.84 \\
      & DPP + \Method{} & 65.72 & 77.04 & 72.50 & 71.75 & 54.88 & \textbf{61.68} & \textbf{65.25} & \textbf{60.60} \\
      & MMR + Min--Max & 64.56 & 73.54 & 70.45 & 69.52 & 52.00 & 52.96 & 61.90 & 55.62 \\
      & MMR + \Method{} & 66.56 & 75.73 & 72.45 & 71.58 & \textbf{55.96} & 61.56 & 63.20 & 60.24 \\
    \midrule
    \multirow{11}{*}{Qwen3-VL-8B}
      & \textcolor{gray}{Full} & \textcolor{gray}{85.36} & \textcolor{gray}{94.11} & \textcolor{gray}{80.85} & \textcolor{gray}{86.77} & \textcolor{gray}{85.36} & \textcolor{gray}{94.11} & \textcolor{gray}{80.85} & \textcolor{gray}{86.77} \\
      & FastV & 42.56 & 44.17 & 56.15 & 47.63 & 23.64 & 25.20 & 37.90 & 28.91 \\
      & DivPrune & 59.16 & 63.12 & 63.70 & 61.99 & 40.76 & 42.55 & 53.95 & 45.75 \\
      & DART & 54.68 & 46.84 & 63.35 & 54.96 & 38.96 & 28.72 & 49.20 & 38.96 \\
      & CDPruner & 44.52 & 49.49 & 58.00 & 50.67 & 27.68 & 31.64 & 46.70 & 35.34 \\
      & AgilePruner & 55.00 & 65.64 & \textbf{67.35} & 62.66 & 31.20 & 43.56 & 54.00 & 42.92 \\
      & Top-$k$ & 44.40 & 55.00 & 64.80 & 54.73 & 26.80 & 36.72 & 51.00 & 38.17 \\
      \subcmidrule{2-10}
      & DPP + Min--Max & 50.52 & 60.48 & 67.10 & 59.37 & 30.76 & 42.26 & 54.25 & 42.42 \\
      & DPP + \Method{} & 54.72 & 64.24 & 67.25 & 62.07 & 37.72 & \textbf{47.74} & \textbf{59.70} & \textbf{48.39} \\
      & MMR + Min--Max & \textbf{61.36} & \textbf{66.01} & 65.60 & \textbf{64.32} & \textbf{41.60} & 43.73 & 56.15 & 47.16 \\
      & MMR + \Method{} & 52.12 & 62.71 & 67.10 & 60.64 & 37.44 & 47.25 & 56.35 & 47.01 \\
    \midrule
    \multirow{11}{*}{InternVL3.5-8B}
      & \textcolor{gray}{Full} & \textcolor{gray}{87.12} & \textcolor{gray}{88.96} & \textcolor{gray}{75.75} & \textcolor{gray}{83.94} & \textcolor{gray}{87.12} & \textcolor{gray}{88.96} & \textcolor{gray}{75.75} & \textcolor{gray}{83.94} \\
      & FastV & 65.84 & 52.74 & 70.85 & 63.14 & 37.88 & 32.02 & 65.15 & 45.02 \\
      & DivPrune & 69.68 & 50.81 & 61.95 & 60.81 & 47.76 & 31.08 & 54.35 & 44.40 \\
      & DART & \textbf{77.44} & 57.20 & 69.55 & 68.06 & \textbf{60.08} & 34.29 & 62.50 & 52.29 \\
      & CDPruner & 59.88 & 38.70 & 63.60 & 54.06 & 41.12 & 24.20 & 56.20 & 40.51 \\
      & AgilePruner & 74.08 & 65.40 & 68.80 & 69.43 & 59.68 & \textbf{49.75} & 61.30 & 56.91 \\
      & Top-$k$ & 76.20 & 63.95 & \textbf{72.10} & 70.75 & 45.64 & 42.82 & 65.75 & 51.40 \\
      \subcmidrule{2-10}
      & DPP + Min--Max & 75.64 & 65.86 & 71.45 & 70.98 & 50.56 & 47.19 & 65.70 & 54.48 \\
      & DPP + \Method{} & 76.24 & \textbf{66.18} & 70.15 & 70.86 & 56.20 & 49.09 & 64.25 & 56.51 \\
      & MMR + Min--Max & 74.28 & 60.15 & 67.15 & 67.19 & 55.56 & 42.92 & 59.70 & 52.73 \\
      & MMR + \Method{} & 76.40 & 65.83 & 71.30 & \textbf{71.18} & 55.48 & 49.54 & \textbf{65.85} & \textbf{56.96} \\
    \midrule
    \multirow{11}{*}{LLaVA-NeXT-8B}
      & \textcolor{gray}{Full} & \textcolor{gray}{69.56} & \textcolor{gray}{71.56} & \textcolor{gray}{76.45} & \textcolor{gray}{72.52} & \textcolor{gray}{69.56} & \textcolor{gray}{71.56} & \textcolor{gray}{76.45} & \textcolor{gray}{72.52} \\
      & FastV & 59.60 & 55.49 & 73.05 & 62.71 & 43.52 & 39.37 & 65.85 & 49.58 \\
      & DivPrune & 54.88 & 53.65 & 72.20 & 60.24 & 43.84 & 41.77 & 68.75 & 51.45 \\
      & DART & 60.20 & 54.57 & 72.65 & 62.47 & \textbf{47.80} & 36.59 & 64.70 & 49.70 \\
      & CDPruner & 44.32 & 45.13 & 67.95 & 52.47 & 32.56 & 29.10 & 61.10 & 40.92 \\
      & AgilePruner & 60.84 & 57.25 & \textbf{73.30} & 63.80 & 46.12 & 46.54 & 68.20 & 53.62 \\
      & Top-$k$ & 60.52 & 56.79 & 72.65 & 63.32 & 45.68 & 39.69 & 66.85 & 50.74 \\
      \subcmidrule{2-10}
      & DPP + Min--Max & 55.24 & 58.72 & 72.20 & 62.05 & 44.44 & 44.66 & 67.85 & 52.32 \\
      & DPP + \Method{} & 56.04 & \textbf{60.95} & 72.80 & 63.26 & 47.40 & \textbf{48.81} & \textbf{69.60} & \textbf{55.27} \\
      & MMR + Min--Max & 54.52 & 54.57 & 71.95 & 60.35 & 44.28 & 42.56 & 68.85 & 51.90 \\
      & MMR + \Method{} & \textbf{61.40} & 59.37 & 72.50 & \textbf{64.42} & 44.32 & 46.97 & 68.10 & 53.13 \\
    \midrule
    \multirow{8}{*}{Qwen4-35B-A3B}
      & \textcolor{gray}{Full} & \textcolor{gray}{85.76} & \textcolor{gray}{92.05} & \textcolor{gray}{78.35} & \textcolor{gray}{85.39} & \textcolor{gray}{85.76} & \textcolor{gray}{92.05} & \textcolor{gray}{78.35} & \textcolor{gray}{85.39} \\
      & DivPrune & 65.28 & 60.84 & \textbf{65.80} & 63.97 & 47.52 & 38.58 & 55.80 & 47.30 \\
      & AgilePruner & \textbf{68.40} & 70.97 & 65.20 & \textbf{68.19} & 49.52 & \textbf{53.53} & \textbf{59.95} & \textbf{54.33} \\
      & Top-$k$ & 61.76 & 68.96 & 64.15 & 64.96 & 41.80 & 50.83 & 59.40 & 50.68 \\
      \subcmidrule{2-10}
      & DPP + Min--Max & 64.04 & 70.36 & 64.60 & 66.33 & 43.64 & 52.40 & 59.40 & 51.81 \\
      & DPP + \Method{} & 66.44 & 71.17 & 64.85 & 67.49 & \textbf{49.88} & 51.58 & 58.60 & 53.35 \\
      & MMR + Min--Max & 65.52 & 63.35 & 65.65 & 64.84 & 48.24 & 43.90 & 57.35 & 49.83 \\
      & MMR + \Method{} & 65.12 & \textbf{71.37} & 65.45 & 67.31 & 49.60 & 52.12 & 59.20 & 53.64 \\
    \bottomrule
  \end{tabularx}
\end{table}

\begin{table}[t]
  \caption{Score changes (\Method{} minus Min--Max, percentage points) with paired 95\% CIs. Averages weight the benchmarks equally.}
  \label{tab:cross_ci}
  \centering
  \small
  \setlength{\tabcolsep}{3pt}
  \begin{tabularx}{\textwidth}{@{}ll*{4}{>{\centering\arraybackslash}X}@{}}
    \toprule
    \multirow{2}{*}[-2pt]{Model} & \multirow{2}{*}[-2pt]{Benchmark} & \multicolumn{2}{c}{DPP} & \multicolumn{2}{c}{MMR} \\
    \cmidrule(lr){3-4}\cmidrule(l){5-6}
    & & 25\% & 12.5\% & 25\% & 12.5\% \\
    \midrule
    \multirow{4}{*}{Qwen2.5-VL-7B} & ChartQA & +1.36 [+0.16, +2.56] & +3.84 [+2.28, +5.36] & +2.00 [+0.48, +3.48] & +3.96 [+2.32, +5.60] \\
     & DocVQA & +5.01 [+4.21, +5.78] & +7.24 [+6.25, +8.24] & +2.20 [+1.05, +3.32] & +8.60 [+7.32, +9.91] \\
     & VQAv2 & +1.40 [+0.30, +2.45] & +6.20 [+4.55, +7.80] & +2.00 [+0.35, +3.65] & +1.30 [\textminus{}0.50, +3.10] \\
     & \cellcolor{avgcol}Avg. & \cellcolor{avgcol}+2.59 [+1.97, +3.19] & \cellcolor{avgcol}+5.76 [+4.94, +6.57] & \cellcolor{avgcol}+2.07 [+1.24, +2.89] & \cellcolor{avgcol}+4.62 [+3.70, +5.53] \\
    \submidrule
    \multirow{4}{*}{Qwen3-VL-8B} & ChartQA & +4.20 [+2.88, +5.56] & +6.96 [+5.48, +8.48] & \textminus{}9.24 [\textminus{}11.20, \textminus{}7.32] & \textminus{}4.16 [\textminus{}6.12, \textminus{}2.08] \\
     & DocVQA & +3.75 [+2.98, +4.51] & +5.49 [+4.55, +6.40] & \textminus{}3.30 [\textminus{}4.60, \textminus{}2.00] & +3.52 [+2.21, +4.81] \\
     & VQAv2 & +0.15 [\textminus{}0.85, +1.15] & +5.45 [+3.90, +7.00] & +1.50 [\textminus{}0.15, +3.25] & +0.20 [\textminus{}1.75, +2.10] \\
     & \cellcolor{avgcol}Avg. & \cellcolor{avgcol}+2.70 [+2.09, +3.33] & \cellcolor{avgcol}+5.97 [+5.17, +6.75] & \cellcolor{avgcol}\textminus{}3.68 [\textminus{}4.64, \textminus{}2.72] & \cellcolor{avgcol}\textminus{}0.15 [\textminus{}1.18, +0.89] \\
    \submidrule
    \multirow{4}{*}{InternVL3.5-8B} & ChartQA & +0.60 [\textminus{}0.52, +1.72] & +5.64 [+3.88, +7.48] & +2.12 [+0.68, +3.56] & \textminus{}0.08 [\textminus{}2.04, +1.88] \\
     & DocVQA & +0.32 [\textminus{}0.48, +1.11] & +1.90 [+0.95, +2.86] & +5.68 [+4.57, +6.82] & +6.62 [+5.51, +7.76] \\
     & VQAv2 & \textminus{}1.30 [\textminus{}2.35, \textminus{}0.25] & \textminus{}1.45 [\textminus{}2.85, \textminus{}0.10] & +4.15 [+2.60, +5.70] & +6.15 [+4.50, +7.85] \\
     & \cellcolor{avgcol}Avg. & \cellcolor{avgcol}\textminus{}0.13 [\textminus{}0.70, +0.46] & \cellcolor{avgcol}+2.03 [+1.21, +2.85] & \cellcolor{avgcol}+3.98 [+3.19, +4.78] & \cellcolor{avgcol}+4.23 [+3.27, +5.17] \\
    \submidrule
    \multirow{4}{*}{LLaVA-NeXT-8B} & ChartQA & +0.80 [\textminus{}0.60, +2.24] & +2.96 [+1.40, +4.48] & +6.88 [+5.16, +8.60] & +0.04 [\textminus{}1.72, +1.80] \\
     & DocVQA & +2.22 [+1.41, +3.05] & +4.16 [+3.22, +5.11] & +4.80 [+3.71, +5.87] & +4.42 [+3.28, +5.50] \\
     & VQAv2 & +0.60 [\textminus{}0.30, +1.50] & +1.75 [+0.50, +3.00] & +0.55 [\textminus{}0.75, +1.90] & \textminus{}0.75 [\textminus{}2.20, +0.70] \\
     & \cellcolor{avgcol}Avg. & \cellcolor{avgcol}+1.21 [+0.57, +1.83] & \cellcolor{avgcol}+2.96 [+2.21, +3.69] & \cellcolor{avgcol}+4.08 [+3.28, +4.88] & \cellcolor{avgcol}+1.24 [+0.40, +2.08] \\
    \submidrule
    \multirow{4}{*}{Qwen4-35B-A3B} & ChartQA & +2.40 [+0.92, +3.88] & +6.24 [+4.48, +7.96] & \textminus{}0.40 [\textminus{}2.12, +1.36] & +1.36 [\textminus{}0.56, +3.28] \\
     & DocVQA & +0.81 [\textminus{}0.07, +1.68] & \textminus{}0.82 [\textminus{}1.90, +0.26] & +8.02 [+6.76, +9.23] & +8.22 [+6.90, +9.47] \\
     & VQAv2 & +0.25 [\textminus{}1.05, +1.55] & \textminus{}0.80 [\textminus{}2.45, +0.85] & \textminus{}0.20 [\textminus{}1.70, +1.25] & +1.85 [+0.15, +3.55] \\
     & \cellcolor{avgcol}Avg. & \cellcolor{avgcol}+1.15 [+0.45, +1.87] & \cellcolor{avgcol}+1.54 [+0.66, +2.41] & \cellcolor{avgcol}+2.47 [+1.61, +3.35] & \cellcolor{avgcol}+3.81 [+2.84, +4.77] \\
    \bottomrule
  \end{tabularx}
\end{table}

\FloatBarrier
\subsection{Paired Changes by Benchmark}
\label{app:paired_gains}

\Cref{tab:cross_ci} reports the effect of switching from Min--Max to \Method{} within each rule. For example, on DocVQA at 25\% retention, the mean Jaccard overlap of MMR with the top-$k$ set increases by 0.495 on Qwen3-VL and 0.497 on LLaVA-NeXT. Yet the MMR score falls by 3.30 percentage points on Qwen3-VL (CI \mbox{[\textminus{}4.60, \textminus{}2.00]} for the change) and rises by 4.80 percentage points on LLaVA-NeXT (CI \mbox{[+3.71, +5.87]}). Similar increases in overlap can thus accompany opposite changes in performance.

\subsection{Changes in the DPP--MMR Gap}
\label{app:interaction}

\Cref{tab:interactions} reports the DPP--MMR gaps ($\Delta$) and paired interactions ($I$) from \cref{fig:gaps}. In each of 10,000 shared bootstrap replicates (seed 42), we resample 2,500 ChartQA questions, 5,349 DocVQA questions, and 2,000 intact VQAv2 pairs with replacement (unclustered by image, equal benchmark weights), subtracting the Min--Max gap from the \Method{} gap to obtain $I$. Across all ten settings, $I>0$ on Qwen2.5-VL, Qwen3-VL, and LLaVA-NeXT at 12.5\% retention (where DivPrune beats Top-$k$ in \cref{tab:per_benchmark}), and $I<0$ on InternVL3.5, Qwen4, and LLaVA-NeXT at 25\% retention (where Top-$k$ leads).

We treat the ten interaction contrasts as one exploratory family. With a Bonferroni correction for ten comparisons at a familywise level of 0.05 (0.25th and 99.75th bootstrap percentiles), the resulting 99.5\% confidence intervals for $I$ exclude zero in seven settings, while the 95\% gap intervals under each mapping are pointwise. Resampling clusters of questions or intact pairs linked by shared images leaves six significant shifts, as the 99.5\% interval for LLaVA-NeXT at 12.5\% retention includes zero.

\begin{table}[t]
  \caption{DPP--MMR performance gaps ($\Delta$) and their changes from Min--Max to \Method{} ($I$), in percentage points, for the ten comparisons in \cref{fig:gaps}.}
  \label{tab:interactions}
  \centering
  \small
  \setlength{\tabcolsep}{3pt}
  \begin{tabular*}{\textwidth}{@{\extracolsep{\fill}}llccc@{}}
    \toprule
    Model & Score map & $\Delta$ (95\% CI) & $I$ (95\% CI) & $I$ (99.5\% CI) \\
    \midrule
    \multicolumn{5}{c}{\textbf{25\% retention}} \\
    \addlinespace[2pt]
    \multirow{2}{*}{Qwen2.5-VL-7B} & Min--Max & \textminus{}0.35 [\textminus{}1.22, +0.51] & \multirow{2}{*}{+0.52 [\textminus{}0.58, +1.61]} & \multirow{2}{*}{[\textminus{}1.10, +2.07]} \\
     & \Method{} & +0.17 [\textminus{}0.40, +0.74] &  &  \\
    \submidrule
    \multirow{2}{*}{Qwen3-VL-8B} & Min--Max & \textminus{}4.96 [\textminus{}5.95, \textminus{}3.96] & \multirow{2}{*}{+6.38 [+5.18, +7.58]} & \multirow{2}{*}{[+4.64, +8.08]} \\
     & \Method{} & +1.43 [+0.83, +2.02] &  &  \\
    \submidrule
    \multirow{2}{*}{InternVL3.5-8B} & Min--Max & +3.79 [+3.01, +4.57] & \multirow{2}{*}{\textminus{}4.11 [\textminus{}5.15, \textminus{}3.05]} & \multirow{2}{*}{[\textminus{}5.57, \textminus{}2.58]} \\
     & \Method{} & \textminus{}0.32 [\textminus{}0.88, +0.26] &  &  \\
    \submidrule
    \multirow{2}{*}{LLaVA-NeXT-8B} & Min--Max & +1.71 [+0.93, +2.50] & \multirow{2}{*}{\textminus{}2.87 [\textminus{}4.00, \textminus{}1.74]} & \multirow{2}{*}{[\textminus{}4.46, \textminus{}1.26]} \\
     & \Method{} & \textminus{}1.16 [\textminus{}1.86, \textminus{}0.48] &  &  \\
    \submidrule
    \multirow{2}{*}{Qwen4-35B-A3B} & Min--Max & +1.49 [+0.61, +2.39] & \multirow{2}{*}{\textminus{}1.32 [\textminus{}2.46, \textminus{}0.17]} & \multirow{2}{*}{[\textminus{}2.98, +0.33]} \\
     & \Method{} & +0.17 [\textminus{}0.49, +0.84] &  &  \\
    \midrule
    \multicolumn{5}{c}{\textbf{12.5\% retention}} \\
    \addlinespace[2pt]
    \multirow{2}{*}{Qwen2.5-VL-7B} & Min--Max & \textminus{}0.78 [\textminus{}1.76, +0.20] & \multirow{2}{*}{+1.14 [\textminus{}0.06, +2.37]} & \multirow{2}{*}{[\textminus{}0.56, +2.83]} \\
     & \Method{} & +0.36 [\textminus{}0.33, +1.06] &  &  \\
    \submidrule
    \multirow{2}{*}{Qwen3-VL-8B} & Min--Max & \textminus{}4.74 [\textminus{}5.81, \textminus{}3.66] & \multirow{2}{*}{+6.11 [+4.85, +7.39]} & \multirow{2}{*}{[+4.22, +7.97]} \\
     & \Method{} & +1.37 [+0.71, +2.04] &  &  \\
    \submidrule
    \multirow{2}{*}{InternVL3.5-8B} & Min--Max & +1.76 [+0.77, +2.74] & \multirow{2}{*}{\textminus{}2.20 [\textminus{}3.49, \textminus{}0.87]} & \multirow{2}{*}{[\textminus{}4.09, \textminus{}0.34]} \\
     & \Method{} & \textminus{}0.44 [\textminus{}1.21, +0.33] &  &  \\
    \submidrule
    \multirow{2}{*}{LLaVA-NeXT-8B} & Min--Max & +0.42 [\textminus{}0.44, +1.28] & \multirow{2}{*}{+1.72 [+0.53, +2.91]} & \multirow{2}{*}{[+0.03, +3.44]} \\
     & \Method{} & +2.14 [+1.46, +2.83] &  &  \\
    \submidrule
    \multirow{2}{*}{Qwen4-35B-A3B} & Min--Max & +1.99 [+0.98, +2.97] & \multirow{2}{*}{\textminus{}2.27 [\textminus{}3.56, \textminus{}1.00]} & \multirow{2}{*}{[\textminus{}4.15, \textminus{}0.43]} \\
     & \Method{} & \textminus{}0.29 [\textminus{}1.08, +0.51] &  &  \\
    \bottomrule
  \end{tabular*}
\end{table}

\FloatBarrier
\paragraph{Sensitivity to numerical fallback.}
All 163 fallback steps in the four-way comparisons occur on three LLaVA-NeXT DocVQA questions at 25\% retention under Min--Max DPP. On each, all four configurations achieve the same ANLS. Removing the three questions leaves $I=-2.871$ percentage points to three decimals.

\paragraph{Reversals by benchmark.}
To examine whether reversals also occur on individual benchmarks, we repeat the comparison separately for each benchmark (\cref{tab:benchmark_reversals}). On all three benchmarks, the ranking reverses in more than half of the ten model--budget settings, with at least one reversal per benchmark meeting the criteria for statistical support.

\begin{table}[htbp]
  \caption{Reversals and performance gap shifts across five models and two retention rates per benchmark. We apply Bonferroni correction to the 30 benchmark-level tests of $I$. Supported reversals require a significant shift and pointwise 95\% confidence intervals for the two gaps on opposite sides of zero.}
  \label{tab:benchmark_reversals}
  \centering
  \small
  \begin{tabular*}{0.78\textwidth}{@{\extracolsep{\fill}}lccc@{}}
    \toprule
    \multirow{2}{*}{Benchmark} & Observed & Significant & Supported \\
    & reversals & shifts & reversals \\
    \midrule
    ChartQA & 7/10 & 5/10 & 1/10 \\
    DocVQA & 6/10 & 7/10 & 2/10 \\
    VQAv2 & 6/10 & 4/10 & 3/10 \\
    \midrule
    Total & 19/30 & 16/30 & 6/30 \\
    \bottomrule
  \end{tabular*}
\end{table}

\clearpage
\section{Generalization and Sensitivity Details}
\label{app:additional}

\subsection{Coverage Selection}
\label{app:spacing_sweep}

For SCOPE \citep{deng2025scope}, we initialize each visual token's maximum similarity to zero and sum the increases across all tokens. We multiply this coverage gain by the candidate's relevance score, floored at $10^{-6}$.

For \cref{tab:spacing_sweep}, we use the same layer-2 features, question tokens, and retention rate (12.5\%) for all three rules. We share 10,000 paired bootstrap draws across the six configurations, resampling questions for ChartQA and DocVQA and intact pairs for VQAv2. To measure the change in SCOPE's lead over each rule, we subtract its lead under Min--Max from its lead under \Method{} in each draw.

\subsection{MMR Weight Sensitivity}
\label{app:c_mmr}

We examine whether adjusting the diversity weight $\alpha$ can compensate for a change in score spacing. For $c>0$, multiplying all relevance scores in \cref{eq:mmr} by $c$ gives the same MMR choices as using the original scores with diversity weight $\alpha/[c(1-\alpha)+\alpha]$, assuming exact arithmetic and fixed tie breaking. This follows by dividing the entire selection criterion by $c(1-\alpha)+\alpha$. In contrast, a single weight cannot rescale different gaps by different factors.

\begin{figure}[t]
  \centering
  \includegraphics[width=\textwidth]{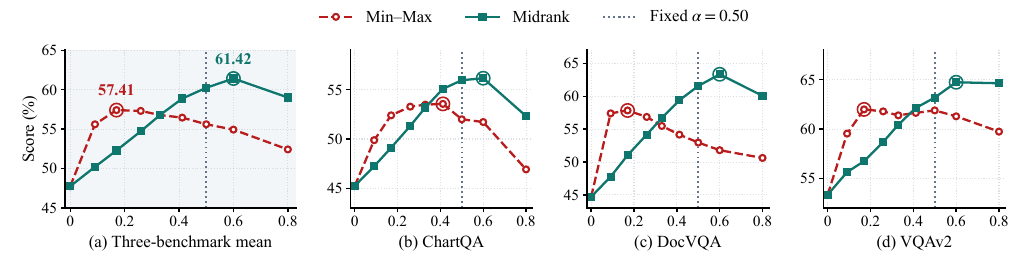}
  \caption{MMR scores versus diversity weight $\alpha$ on Qwen2.5-VL-7B at 12.5\% retention. Panel (a) averages scores across the three benchmarks at each shared weight, and panels (b)--(d) show individual benchmarks. Rings mark the best observed scores for each mapping, and the dotted line marks the weight used in the main comparison ($\alpha=0.5$).}
  \label{fig:mechanism}
\end{figure}

We compare Min--Max and \Method{} at nine values of $\alpha$ on Qwen2.5-VL at 12.5\% retention (\cref{fig:mechanism}). At $\alpha\approx0.17$, Min--Max achieves its highest observed mean of 57.41, compared with 52.30 for \Method{}. At $\alpha=0.60$, \Method{} reaches its highest observed mean of 61.42, while Min--Max scores 54.94. These results illustrate how score spacing and the diversity weight jointly affect performance. The choice of score mapping therefore warrants consideration alongside weight tuning.

\clearpage
\subsection{Pruning Layer Sensitivity}
\label{app:c_depth}

We test whether the effect of score spacing persists across LLM pruning layers on both Qwen2.5-VL-7B (layers 1--4) and Qwen3-VL-8B (layers 2--4 around its DeepStack visual-feature injections after LLM layers 0, 1, and 2) at 12.5\% retention (\cref{tab:qwen25_depth_abl,tab:deepstack_abl}). At each layer, we recompute the attention scores and visual features and share them across all four configurations. On Qwen2.5-VL, switching from Min--Max to \Method{} improves both rules at every layer and reverses the lead from MMR to DPP at layers 2, 3, and 4. On Qwen3-VL, switching to \Method{} improves DPP's mean score by more than five percentage points at all three layers, whereas the effect on MMR varies across layers, reversing the lead from MMR to DPP at layers 2 and 4 while DPP leads under both mappings at layer 3. Thus, score spacing affects performance across pruning layers, although its impact on the relative performance of the two rules depends on where we prune.

\begin{table}[htbp]
  \caption{Qwen2.5-VL-7B scores (\%) at 12.5\% retention across pruning layers. Layer 2 repeats the main shared-input comparison.}
  \label{tab:qwen25_depth_abl}
  \centering
  \small
  \begin{tabular}{clccc>{\columncolor{avgcol}}c}
    \toprule
    Layer $\ell$ & Configuration & ChartQA & DocVQA & VQAv2 & \cellcolor{white}Avg. \\
    \midrule
      & DPP + Min--Max & 54.80 & 55.80 & 54.80 & 55.13 \\
      & DPP + \Method{} & 56.48 & 61.20 & 61.40 & 59.69 \\
      & MMR + Min--Max & 52.76 & 56.40 & 60.60 & 56.59 \\
      \multirow{-4}{*}{$\ell=1$} & MMR + \Method{} & 56.52 & 62.31 & 60.65 & 59.83 \\
    \submidrule
      & DPP + Min--Max & 51.04 & 54.44 & 59.05 & 54.84 \\
      & DPP + \Method{} & 54.88 & 61.68 & 65.25 & 60.60 \\
      & MMR + Min--Max & 52.00 & 52.96 & 61.90 & 55.62 \\
      \multirow{-4}{*}{$\ell=2$} & MMR + \Method{} & 55.96 & 61.56 & 63.20 & 60.24 \\
    \submidrule
      & DPP + Min--Max & 44.36 & 54.79 & 61.15 & 53.43 \\
      & DPP + \Method{} & 52.08 & 61.64 & 66.40 & 60.04 \\
      & MMR + Min--Max & 50.60 & 52.94 & 62.05 & 55.20 \\
      \multirow{-4}{*}{$\ell=3$} & MMR + \Method{} & 50.36 & 60.50 & 64.60 & 58.49 \\
    \submidrule
      & DPP + Min--Max & 43.32 & 61.30 & 61.30 & 55.31 \\
      & DPP + \Method{} & 52.80 & 65.59 & 67.05 & 61.81 \\
      & MMR + Min--Max & 51.56 & 55.23 & 61.90 & 56.23 \\
      \multirow{-4}{*}{$\ell=4$} & MMR + \Method{} & 51.00 & 65.26 & 64.95 & 60.40 \\
    \bottomrule
  \end{tabular}
\end{table}

\begin{table}[htbp]
  \caption{Qwen3-VL-8B scores (\%) at 12.5\% retention. Each block compares both rules at one pruning layer.}
  \label{tab:deepstack_abl}
  \centering
  \small
  \begin{tabular}{clccc>{\columncolor{avgcol}}c}
    \toprule
    Layer $\ell$ & Configuration & ChartQA & DocVQA & VQAv2 & \cellcolor{white}Avg. \\
    \midrule
      & DPP + Min--Max & 30.76 & 42.26 & 54.25 & 42.42 \\
      & DPP + \Method{} & 37.72 & 47.74 & 59.70 & 48.39 \\
      & MMR + Min--Max & 41.60 & 43.73 & 56.15 & 47.16 \\
      \multirow{-4}{*}{$\ell=2$} & MMR + \Method{} & 37.44 & 47.25 & 56.35 & 47.01 \\
    \submidrule
      & DPP + Min--Max & 42.20 & 48.76 & 60.60 & 50.52 \\
      & DPP + \Method{} & 49.64 & 55.01 & 62.60 & 55.75 \\
      & MMR + Min--Max & 44.72 & 47.71 & 56.20 & 49.54 \\
      \multirow{-4}{*}{$\ell=3$} & MMR + \Method{} & 49.28 & 54.37 & 61.15 & 54.93 \\
    \submidrule
      & DPP + Min--Max & 31.96 & 47.55 & 53.15 & 44.22 \\
      & DPP + \Method{} & 42.20 & 52.89 & 58.30 & 51.13 \\
      & MMR + Min--Max & 43.96 & 45.73 & 55.95 & 48.55 \\
      \multirow{-4}{*}{$\ell=4$} & MMR + \Method{} & 41.04 & 51.89 & 56.45 & 49.79 \\
    \bottomrule
  \end{tabular}
\end{table}

\subsection{Alternative Scorers}
\label{app:score_sources}

To check whether score-spacing sensitivity depends on our layer-2 question-averaged attention scorer, we evaluate Min--Max versus \Method{} on two alternative scorers with Qwen2.5-VL-7B at 12.5\% retention (\cref{tab:score_sources}). Because these scorers operate at different layers and use different pipelines, comparisons are made strictly within each scorer. Under FastV's layer-1 last-token attention \citep{chen2024image}, switching to \Method{} improves DPP by 7.43 percentage points and MMR by 6.15 percentage points, reversing which rule leads on all three benchmarks and in the three-benchmark mean. In contrast, under HAWK's head-weighted layer-0 scores \citep{zhu2026hawk}, switching to \Method{} changes DPP by \textminus{}0.26 percentage points and MMR by +0.79 percentage points without reversing the lead. Thus, spacing sensitivity depends on the scorer as well as the selection rule.

\begin{table}[htbp]
  \caption{Qwen2.5-VL-7B scores (\%) at 12.5\% retention under two alternative scorers. Comparisons are paired within each scorer.}
  \label{tab:score_sources}
  \centering
  \small
  \begin{tabular}{llccc>{\columncolor{avgcol}}c}
    \toprule
    Scorer & Configuration & ChartQA & DocVQA & VQAv2 & \cellcolor{white}Avg. \\
    \midrule
      & DPP + Min--Max & 52.84 & 50.06 & 54.80 & 52.57 \\
      & DPP + \Method{} & 56.00 & 62.09 & 61.90 & 60.00 \\
      & MMR + Min--Max & 49.80 & 52.03 & 58.50 & 53.44 \\
      \multirow{-4}{*}{FastV (layer 1)} & MMR + \Method{} & 56.48 & 61.41 & 60.90 & 59.60 \\
    \submidrule
      & DPP + Min--Max & 54.92 & 62.08 & 62.70 & 59.90 \\
      & DPP + \Method{} & 54.44 & 62.34 & 62.15 & 59.64 \\
      & MMR + Min--Max & 55.84 & 64.09 & 63.15 & 61.03 \\
      \multirow{-4}{*}{HAWK (layer 0)} & MMR + \Method{} & 56.84 & 66.47 & 62.15 & 61.82 \\
    \bottomrule
  \end{tabular}
\end{table}

\end{document}